\documentclass[runningheads]{llncs}

\usepackage{silence} 
\usepackage{amssymb}
\usepackage{float}
\usepackage{booktabs}

\usepackage{draftwatermark}
    \SetWatermarkText{PREPRINT}
    \SetWatermarkScale{1}
    \SetWatermarkLightness{0.95}

\usepackage[en-GB]{datetime2}
    
\usepackage[T1]{fontenc}
    \usepackage{lmodern}

\usepackage[section=section, prefix]{glossaries-extra} 
    \newabbreviation{ai}{AI}{artificial intelligence}
    \newabbreviation{api}{API}{application programming interface}
    \newabbreviation[prefix={the\space}]{atom}{ATOM}{Ontology Aware Transportation Model}
    \newabbreviation{ad}{AD}{atomic decomposition}
    \newabbreviation{bert}{BERT}{Bidirectional Encoder Representations from Transformers}
    \newabbreviation{yake}{Yake!}{Yet Another Keyword Extractor}
    \newabbreviation{rake}{RAKE}{Rapid Automatic Keyword Extraction}
    \newabbreviation{cemv}{cEMV}{Contactless \glsxtrshort{emv}}
    \newabbreviation{csv}{CSV}{comma separated value}
    \newabbreviation{dct}{DCT}{Dublin Core Terms}
    \newabbreviation{dcat}{DCAT}{Data Catalog Vocabulary}
    \newabbreviation{dl}{DL}{Description Logic}
    \newabbreviation[prefix={the\space}]{dolce}{DOLCE}{Descriptive Ontology for Linguistic and Cognitive Engineering}
    \newabbreviation{el}{EL}{Existential Language}
    \newabbreviation{emv}{EMV}{Europay, Mastercard, and Visa}
    \newabbreviation{epsrc}{EPSRC}{Engineering and Physical Sciences Research Council}
    \newabbreviation{foaf}{FOAF}{Friend of a Friend}
    \newabbreviation[prefix={the\space}]{eu}{EU}{European Union}
    \newabbreviation{iana}{IANA}{Internet Assigned Numbers Authority}
    \newabbreviation{ide}{IDE}{integrated development environment}
    \newabbreviation{iso}{ISO}{International Organization for Standardization}
    \newabbreviation{geo}{Geo}{WGS84 Geo Positioning}
    \newabbreviation[prefix={the\space}]{gtfs}{GTFS}{General Transit Feed Specification}
    \newabbreviation{inspire}{INSPIRE}{Infrastructure for Spatial Information in the European Community}
    \newabbreviation{iri}{IRI}{Internationalized Resource Identifier}
    \newabbreviation{it}{IT}{Information Technology}
    \newabbreviation{kg}{KG}{knowledge graph}
    \newabbreviation{kgc}{KGC}{knowledge graph construction}
    \newabbreviation{lot}{LOT}{Linked Open Terms}
    \newabbreviation{obo}{OBO}{Open Biomedical Ontologies}
    \newabbreviation{obda}{OBDA}{ontology-based data access}
    \newabbreviation[prefix={the\space}]{onett}{ONETT}{Open NETwork of public Transport application}
    \newabbreviation[prefix={the\space}]{owl}{OWL\,2}{Web Ontology Language}
    \newabbreviation{owldl}{OWL\,2\,DL}{\glsxtrshort{owl} \glsxtrlong{dl}}
    \newabbreviation{owlrl}{OWL\,2\,RL}{\glsxtrshort{owl} \glsxtrlong{rl}}
    \newabbreviation{owlel}{OWL\,2\,EL}{\glsxtrshort{owl} \glsxtrlong{el}}
    \newabbreviation{owlql}{OWL\,2\,QL}{\glsxtrshort{owl} \glsxtrlong{ql}}
    \newabbreviation{ql}{QL}{Query Language}
    \newabbreviation{rdf}{RDF}{Resource Description Framework}
    \newabbreviation{rdfxml}{RDF/XML}{\glsxtrshort{rdf} 1.1 \glsxtrshort{xml} Syntax}
    \newabbreviation{rml}{RML}{\glsxtrshort{rdf} Mapping Language}
    \newabbreviation{rl}{RL}{Rules Language}
    \newabbreviation{robot}{ROBOT}{\glsxtrshort{robot} is an \glsxtrshort{obo} Tool}
    \newabbreviation{shacl}{SHACL}{Shapes Constraint Language}
    \newabbreviation{skos}{SKOS}{Simple Knowledge Organization System}
    \newabbreviation{sparql}{SPARQL}{\glsxtrshort{sparql} Protocol and \glsxtrshort{rdf} Query Language}
    \newabbreviation[longplural={Semantic Web technologies}]{swt}{SWT}{Semantic Web technology}
    \newabbreviation[shortplural={TBoxes}]{tbox}{TBox}{terminological component}
    \newabbreviation{ttl}{Turtle}{Terse \glsxtrshort{rdf} Triple Language}
    \newabbreviation[prefix={the\space}]{trimet}{TriMet}{Tri-County Metropolitan Transportation District of Oregon}
    \newabbreviation{ui}{UI}{user interface}
    \newabbreviation{uk}{UK}{United Kingdom}
    \newabbreviation{uml}{UML}{Unified Modelling Language}
    \newabbreviation{url}{URL}{uniform resource locator}
    \newabbreviation[prefix={the\space}]{usa}{USA}{United States of America}
    \newabbreviation[longplural={virtual knowledge graphs}]{vkg}{VKG}{virtual knowledge graph}
    \newabbreviation{w3c}{W3C}{World Wide Web Consortium}
    \newabbreviation[prefix={the\space}]{widoco}{WIDOCO}{Wizard for DOCumenting Ontologies}
    \newabbreviation{xml}{XML}{eXtensible Markup Language}
    \newabbreviation{xsd}{XSD}{\glsxtrshort{xml} Schema Datatypes in \glsxtrshort{rdf} and \glsxtrshort{owl}}
    
    \makeglossaries
    
\usepackage{graphicx}

\usepackage[
    colorlinks=true,
    linkcolor=blue!50!black,
    citecolor=orange,
    urlcolor=blue
]{hyperref}

\usepackage{listings}
    \lstdefinelanguage{datalog}{%
        morekeywords={NOT, EXISTS, IN, FILTER},
        keywordstyle=\color{blue},
        sensitive=false,
        morecomment=[l][\color{green}]{\#},
        morestring=[b]",
        stringstyle=\color{red},
        alsoletter=?,
    }
    \lstdefinelanguage{scopus}{%
        alsoletter={-/},
        morekeywords=[1]{TITLE-ABS-KEY, DOCTYPE, SUBJAREA},
        morekeywords=[2]{OR, AND, NOT, W/5, W/10},
        keywordstyle=[1]\color{blue},
        keywordstyle=[2]\color{orange},
        sensitive=false,
        morestring=[b]",
        stringstyle=\color{red},
    }
    \lstdefinelanguage{owl}{%
        morekeywords=[1]{SubClassOf, Class, DisjointWith, DisjointClasses},
        morekeywords=[2]{exactly, min, max, value},
        morekeywords=[3]{and, or},
        keywordstyle=[1]\color{blue},
        keywordstyle=[2]\color{orange},
        keywordstyle=[3]\color{red},
        sensitive=false,
        morestring=[b]",
        stringstyle=\color{red},
    }
    \lstdefinestyle{datalog}{%
        language=datalog,
        basicstyle=\ttfamily\small,
        columns=fullflexible,
        keepspaces=true,
        showstringspaces=false,
        frame=single,
        breaklines=true,
        alsoletter=?,
        literate=*
            {?}{{\textcolor{purple}{?}}}1
            {[}{{\textcolor{gray}{[}}}1
            {]}{{\textcolor{gray}{]}}}1
            {,}{{\textcolor{gray}{,}}}1
            {.}{{\textcolor{gray}{.}}}1
            {:-}{{\(\mathrel{:-}\)}}2
    }
    \lstdefinestyle{scopus}{%
        language=scopus,
        basicstyle=\ttfamily\small,
        columns=fullflexible,
        keepspaces=true,
        showstringspaces=false,
        frame=single,
        breaklines=true,
    }
    \lstdefinestyle{owl}{%
        language=owl,
        basicstyle=\ttfamily\small,
        columns=fullflexible,
        keepspaces=true,
        showstringspaces=false,
        frame=single,
        breaklines=true,
    }
\usepackage{microtype}

\usepackage{orcidlink} 

\usepackage{pifont}

\usepackage[htt]{hyphenat} 

\usepackage{siunitx}

\usepackage{subcaption} 

\usepackage{tabularx}

\usepackage{xcolor}

\usepackage{xspace}

\usepackage{cleveref}

\newcommand{\gtfsmadridbench}{\textit{\glsxtrshort{gtfs}-Bench}\xspace}
\newcommand{\field}[1]{\texttt{#1}}
\newcommand{\linkedgtfs}{\textit{Linked-\glsxtrshort{gtfs}}\xspace}
\newcommand{\gtfsschedule}{\textit{\glsxtrshort{gtfs} Schedule}\xspace}
\newcommand{\gtfsrealtime}{\textit{\glsxtrshort{gtfs} Realtime}\xspace}
\newcommand{\gtfsdl}{\textit{\glsxtrshort{gtfs}-\glsxtrshort{dl}\xspace}}
\newcommand{\gtfsrl}{\textit{\glsxtrshort{gtfs}-\glsxtrshort{rl}\xspace}}

\newcommand{\owlready}{\texttt{owlready2}\xspace}
\newcommand{\rdflib}{\texttt{rdflib}\xspace}

\newcommand{\rdfox}{RDFox\xspace}
\newcommand{\hermit}{HermiT\xspace}
\newcommand{\morphkgc}{\texttt{morph-kgc}\xspace}
\newcommand{\pytest}{\texttt{pytest}\xspace}

\begin{document}

\title{A GTFS Application Ontology: Dual-Profiled OWL 2 DL and OWL 2 RL Representations of the General Transit Feed Specification}

\titlerunning{A \glsxtrshort{gtfs} Ontology}

\author{Joseph~D.~Preece~\orcidlink{0000-0002-1854-3578}
    \and Haoruo~Zhao~\orcidlink{0000-0003-1960-6515}
    \and David~Flynn~\orcidlink{0000-0002-1024-3618}
    \and Paul~Harvey~\orcidlink{0000-0003-1243-938X}
}

\authorrunning{J.~D.~Preece et al.}

\institute{University of Glasgow, \glsxtrshort{uk} 
\\ \email{\{\href{mailto:joseph.preece@glasgow.ac.uk}{joseph.preece},haoruo.zhao,david.flynn,paul.harvey\}@glasgow.ac.uk}
}

\maketitle

\begin{abstract}
The \glsxtrfull{gtfs} is a standard for publishing public transport data, used by transit agencies,  researchers, and third-party applications worldwide. Existing semantic representations, most notably \linkedgtfs, demonstrate the potential of \glsxtrshort{rdf}-based publication and have subsequently been used by resources such as \gtfsmadridbench. However, \linkedgtfs primarily focuses on translation into an \glsxtrshort{rdf} vocabulary rather than the formalisation of the specification semantics. This paper presents a dual-profiled ontology for \glsxtrshort{gtfs}, comprising both \glsxtrshort{owldl} and \glsxtrshort{owlrl} artefacts. The \glsxtrshort{owldl} variant provides an expressive and formally grounded conceptualisation of the specification, modelling explicit entities, implicit concepts, and documented constraints. We check consistency with \hermit and demonstrate how the ontology can be used to reveal ambiguities in the documentation. To support scalable reasoning over large \glsxtrshort{gtfs} datasets, we additionally provide a derived \glsxtrshort{owlrl} variant and accompanying Datalog rules for efficient materialisation. We evaluate this variant through a suite of \num{80} \glsxtrshort{sparql} queries. Mappings to \linkedgtfs are declared using \glsxtrshort{skos}, and we use \glsxtrlong{ad} to evaluate the structural evolution from the previous work. This work provides a foundation for the development of \glsxtrshort{gtfs} knowledge graphs and further research into automated reasoning over public transport data.

\keywords{Ontology Engineering \and
\glsxtrlong{gtfs} \and
\glsxtrshort{owldl} \and
\glsxtrshort{owlrl} \and
Knowledge Graph Reasoning}
\end{abstract}

\section{Introduction}

\subsection{\Glsxtrshort{gtfs}: Standardising Public Transit Data for Interoperability}

\begin{figure}[ht]
    \centering
    \includegraphics[
        width=0.5\textwidth,
        trim=10cm 9cm 15cm 9cm, 
        clip
    ]{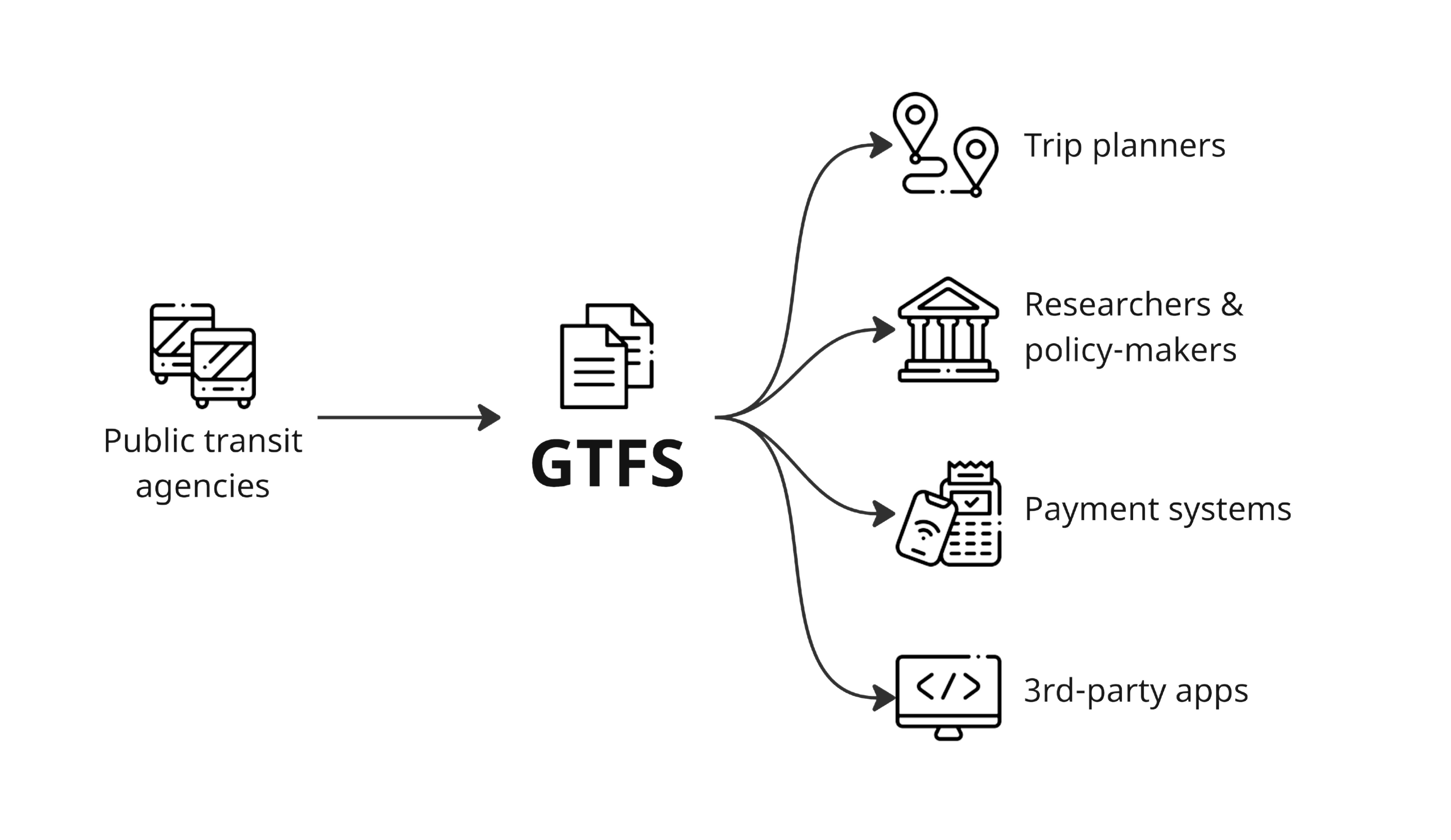}
    \caption{\Gls{gtfs} is widely adopted in the transport sector by various stakeholders~\cite[\href{https://gtfs.org/assets/what-is-gtfs-001.png}{what-is-gtfs-001.png}]{GeneralTransitFeed2026}. (Image redistributed from the \gls{gtfs} website under \href{https://creativecommons.org/licenses/by/3.0/}{CC BY 3.0.})}
    \label{fig:what-is-gtfs-1}
\end{figure}

\Pgls{gtfs} is a standardised data format that enables public transit agencies to ``publish their transit data in a format that can be consumed by a wide variety of software applications''~\cite[\href{https://gtfs.org/getting-started/what-is-gtfs/}{Getting Started}]{GeneralTransitFeed2026}. First conceived in 2005 by employees of Google\footnote{It was previously known as the Google Transit Feed Specification.} and \pgls{trimet}, it has since been adopted by transit agencies the world over. By adopting \gls{gtfs}, transit agencies may more easily share data with trip planners, researchers and policy makers, payment systems, and third-party applications (\Cref{fig:what-is-gtfs-1}).
For example, public transport routing on Google Maps is enabled by \gls{gtfs}.

\Gls{gtfs} is split into two feeds
: \gtfsschedule, which presents static information on routes, timetables, and agencies in \texttt{.txt} files; and \gtfsrealtime, which provides up-to-date information and alerts for the network, making reference to \gtfsschedule. 
The majority of components within \gls{gtfs} feeds are optional: for example, \gtfsschedule requires only seven of the possible \num{32} files to be compliant. The specification describes all definitions, required files (including the fields and datatypes), presence conditions, and cardinalities.

\Gls{gtfs} has been widely adopted in the transport industry~\cite{satomuraOptimizingUIDesign2025}, which has benefitted from having such a standard~\cite{wongLeveragingGeneralTransit2013}. As of June 2022, \SI{75}{\percent} of transit agencies within \pgls{usa} had adopted \gls{gtfs}~\cite{voulgarisPredictorsEarlyAdoption2023}, with market penetration continuing to rise steadily. There exists a plethora of community-built resources for \gls{gtfs} to aid analysis, such as the \texttt{gtfs2gps} package to convert \gls{gtfs} feeds into trajectory data~\cite{pereiraExploringTimeGeography2022}, and \num{13} \gtfsschedule validators to ensure that \gls{gtfs} datasets comply with the specification~\cite[\href{https://gtfs.org/resources/producing-data/\#gtfs-validators}{Producing Data}]{GeneralTransitFeed2026}. However, barriers to adoption remain. The process of creating \gls{gtfs} data is a complex and time-consuming task, and improved \glspl{ui} have been proposed to expand the group of users beyond \gls{it} specialists and specialised contractors~\cite{satomuraSupportToolConverting2024,satomuraOptimizingUIDesign2025}. There are perceptions that \gtfsrealtime has not been as well adopted due to the difficulty of matching identifiers~\cite{lopesForecastingBusArrival2025}. It has been found that agencies with higher ridership have tended to adopt \gls{gtfs} earlier~\cite{voulgarisPredictorsEarlyAdoption2023}.

\subsection{Previous Integrations with Semantic Web Technologies}
Given the parallel development of \gls{gtfs} and \glspl{swt} throughout the early 21st century, and the potential advantages of having a consistent vocabulary for concepts within \gls{gtfs}, it follows that there have been a number of approaches to integrate them. We review a corpus of \num{15} studies; please refer to \Cref{sec:lit-review-methods} for methodological details on how this corpus was obtained.

\noindent\textbf{Early Semantic Approaches}\quad
\linkedgtfs was the first approach to map \gls{gtfs} terms to \gls{rdf} \cite{colpaertLinkedgtfs2016}. The intent was to remain ``close to the \glsxtrshort{csv} reference'', and to incorporate \gls{gtfs} into wider shared vocabulary. The authors provide a \gls{ttl} file that inherits from \gls{dct}~\cite{DCMIMetadataTerms2020}, \gls{dcat}~\cite{DataCatalogVocabulary2024}, \gls{foaf}~\cite{brickleyFriendFriendVocabulary2014}, and \href{https://schema.org/}{schema.org}~\cite{Schemaorg}. \linkedgtfs was originally developed in 2015, with limited development activity following a major commit on \DTMdate{2016-01-19}~\cite[\texttt{\href{https://github.com/OpenTransport/linked-gtfs/blob/fc12d51feed4a29cb83384b360de5df8c5c5a7db/gtfs.ttl}{ac3a0eb}}]{colpaertLinkedgtfs2016}. A subsequent contribution was proposed on \DTMdate{2022-03-20} by a subset of the authors of \gtfsmadridbench~\cite[\texttt{\href{https://github.com/Shghazy/linked-gtfs/blob/8566ab1f20b4bf988db7a4eafa7ca1f010de38ce/gtfs.ttl}{8566ab1}}]{colpaertLinkedgtfs2016}, and development resumed on \DTMdate{2026-12-16}, merging the pull request and substantially extending coverage of the current \gls{gtfs} specification~\cite[\texttt{\href{https://github.com/OpenTransport/linked-gtfs/blob/77b020955454bc871cf91834f67e23f750d2c240/gtfs.ttl}{77b0209}}]{colpaertLinkedgtfs2016}.

Another early ontology, named \Pgls{atom}, is aligned with \pgls{dolce}, the \gls{inspire} directive, and \gls{gtfs} to ``tackle ... terminological diversity'' and ``link different transportation datasets''~\cite{dasATOMOntologyAware2017}. Though the authors make specific reference to the derivation of concepts from \gls{gtfs}, it is not an ontology that is a direct mapping of \gls{gtfs}, and uptake of it appears to be minimal.

\noindent\textbf{Alignment With the Transmodel Standard}\quad
Transmodel provides an abstract model of transportation concepts, along with exchange formats to share transport data~\cite{Transmodel}. Given the nature of Transmodel, and that it is actively maintained by \pgls{eu}, there is motivation for ontologies to align with it. \Pgls{onett} was an initial move to achieve this by using declarative mappings to transform \gls{gtfs} data into \gls{rdf} according to an ontology based on Transmodel~\cite{chaves-fragaOnettSystematicKnowledge2019}. More recent work applied the \gls{lot} methodology to create an ontology aligned with Transmodel to describe the domain of buses within the public transit sector~\cite{ruckhausApplyingLOTMethodology2023}. Neither study provides a low-level representation of \gls{gtfs}, instead using vocabulary to incorporate into new, mid-level ontologies.

\noindent\textbf{Knowledge Graph Construction and Virtual Knowledge Graphs} \quad
The majority of previous \gls{swt} work aligned with \gls{gtfs} is associated with the development of \gls{kgc} engines and \glspl{vkg}~\cite{xiaoVirtualKnowledgeGraphs2019}. \Glspl{vkg}, also known as \gls{obda}~\cite{xiaoOntologybasedDataAccess2018}, present data from heterogenous sources as a unified \gls{kg} without physically moving data into a single graph database. This approach has the potential to reduce storage costs, and to always use the latest state of the data extracted from the source itself. Existing \gls{obda} approaches have differed in format support, mapping languages, and query expressivity, and subsequently required a comprehensive benchmark~\cite{chaves-fragaGTFSMadridBenchBenchmarkVirtual2020}. \gtfsmadridbench was proposed as a solution~\cite{chaves-fragaGTFSMadridBenchBenchmarkVirtual2020} to this: based on \linkedgtfs~\cite{colpaertLinkedgtfs2016}, it generates datasets (derived from the Madrid Metro's \gls{gtfs} feeds), mappings across major declarative languages, a query set of \num{18} \gls{sparql} queries, and metrics for performance regarding \gls{kgc}. Numerous studies have since adopted this benchmark~\cite{arenas-guerreroKnowledgeGraphConstruction2021,chaves-fragaEnhancingVirtualOntology2021,bakkenMaplibInteractiveLiteral2023,devleeschauwerRMLStreamerReferenceConditions2023,devleeschauwerRMLStreamerReferenceConditions2023,arenas-guerreroHandlingDataTransformations2024,devleeschauwerRMLviewtoCSVProofofconceptImplementation2024}, and it remains a significant tool within this field. \gtfsmadridbench was last updated on \DTMdate{2025-03-20}~\cite[\texttt{\href{https://github.com/oeg-upm/gtfs-bench/blob/7fcdaa7456ef506d9eb2d7354550d35eb0209932/ontology/gtfs.ttl}{61c2bf9}}]{chavesGtfsbench2016}, although its updated version of \linkedgtfs is not presented as a stand-alone artefact.

\noindent\textbf{Other Work}\quad
Other studies have \textit{used} \gls{gtfs} and/or provided datasets. Morph-Skyline is an architecture that constitutes a \gls{vkg}, a relational schema, and a mapping to perform skyline queries~\cite{goncalvesMorphskylineSkylineQueries2020}, and is tested on \Gls{gtfs} data from Madrid. \gls{gtfs} has also been used to test automated metadata extraction using \gls{bert}, \gls{yake}, \gls{rake}, TextRank, and ChatGPT~\cite{ahmedReimaginingOpenData2023}.

\subsection{Motivations for This Study}

Both \linkedgtfs and \gtfsmadridbench provide valuable foundations for representing and querying \gls{gtfs} data. In particular, we recognise the value of \gtfsmadridbench as a benchmarking tool, particularly the importance of maintaining a fixed ontology version to ensure consistency across benchmarking studies. However, their primary emphasis is on data mapping to \gls{rdf}. This motivates the development of a complementary ontology that formally captures the semantics and constraints of the current \gls{gtfs} specification, while supporting reproducibility, extensibility, and automated reasoning. As such, the motivation concerns the representation of implicit knowledge within \gls{gtfs} using the reasoning capabilities of \pgls{owl}. For example, rather than querying the value of the wheelchair accessibility field associated with a stop, we seek to infer its membership in a class such as \field{WheelchairAccessibleStop}. This enables applications to query inferred accessibility classifications directly, without requiring each application to independently interpret the underlying \gls{gtfs} fields.




\section{Methods}
\subsection{Scope} \label{sec:scope}
\Gls{owl}~\cite{bechhoferOWLWebOntology2004,grauOWL2Next2008} is a \gls{w3c} standard that is widely used for the formal representation of knowledge in a machine-readable form. In developing the \gls{gtfs} ontology, we are concerned with both the expressive power of the ontology language and the efficiency of reasoning and query answering over potentially large \gls{gtfs} datasets. We thus do not initially restrict the expressivity of the ontology beyond requiring it to conform to \glsxtrshort{owldl} profile, whose expressivity is bounded by that of the \gls{dl}~\cite{baaderIntroductionDescriptionLogic2017a} $\mathcal{SROIQ}$~\cite{horrocksEvenMoreIrresistible2006} extended with datatypes. This allows us to use expressive constructs, such as complex class descriptions and equivalence axioms, to capture knowledge that is implicit in the \gls{gtfs} specification. 

However, given the widespread use of \gls{gtfs} in the transport domain, it is also desirable to support efficient reasoning and query answering over large datasets. Recent advances in reasoning and query answering with \glsxtrshort{owlrl} ontologies and Datalog rules suggest that efficient reasoning over large \gls{rdf} datasets is feasible in practice. For example, \rdfox~\cite{nenovRDFoxHighlyscalableRDF2015} has been shown to support efficient data loading and query answering over the Dow Jones Knowledge Graph, which comprises approximately 2.6\,billion \gls{rdf} triples~\cite{horrocksDowJonesKnowledge2022}. During discussions between domain experts and ontology engineers, we therefore seek, wherever possible, to capture the semantics of the \gls{gtfs} specification using axioms that conform to the \glsxtrshort{owlrl} profile. We also consider modelling knowledge from the \gls{gtfs} specification using Datalog rules, which are supported by highly scalable reasoning systems such as \rdfox. From the resulting \glsxtrshort{owldl} ontology, we derive a sub-ontology that conforms to the \glsxtrshort{owlrl} profile. 
We thus provide two versions of the ontology for applications with different requirements on expressivity and reasoning efficiency. 

The scope of the artefact currently focuses on the seven required (or conditionally required) files of the \gtfsschedule specification: Agency, Routes, Trips, Stops, Stop Times, Calendar, and Calendar Dates. This decision was made for three reasons. First, these files constitute the minimum information required to describe a valid \gtfsschedule feed and therefore capture the core operational concepts~\cite[\href{https://github.com/google/transit/blob/2ce6aa79e3fa7bdbaf19d2a12765cee5b9fdd699/gtfs/spec/en/reference.md\#dataset-files}{\texttt{3c9e7b9}}]{Transit}. Second, the objective of this work is to investigate how the rules, constraints, and implicit semantics of \gls{gtfs} can be represented within \gls{owl} rather than to provide exhaustive coverage of every optional feature of the specification. Restricting the scope to the mandatory components allowed the modelling decisions and reasoning patterns to be developed and evaluated on the most widely applicable subset of \gls{gtfs}. Third, \gtfsschedule is inherently modular, with many optional files extending the core schedule model through additional functionality such as fares, pathways, shapes, and translations. As a result, the ontology has been designed so that these supplementary components can be incorporated incrementally in future versions without requiring changes to the foundational concepts established. Because numerous \gtfsschedule validators already exist~\cite[\href{https://gtfs.org/resources/producing-data/\#gtfs-validators}{Producing Data}]{GeneralTransitFeed2026}, there is a minimal need to develop equivalent \gls{swt} tools to perform validation, such as supplementary \gls{shacl}~\cite{ShapesConstraintLanguage2017} files. While this would be an interesting future endeavour, we deem it beyond scope for this artefact. Instead, our focus remains on the semantics of \gtfsschedule. 


\subsection{Ontology Engineering Process}
The ontologies were developed and generated using a Python script--based workflow. This maximises reproducibility and simplifies maintenance by propagating changes to both ontologies and \gls{rml} mappings. The primary ontology is \gtfsdl, generated using the \rdflib~\cite{krechRDFLib2023} and \owlready~\cite{lamyOwlreadyOntologyorientedProgramming2017,lamyOwlready22020} libraries. The resulting ontology was serialised as \glsxtrshort{rdfxml}~\cite{gandonRDF11XML2014} and subsequently converted to \gls{ttl} for publication and inspection.


Quality assurance was integrated into the workflow. The generated ontologies were checked for \gls{owl} profile conformance and logical consistency using \glsxtrshort{robot}~\cite{jacksonROBOTToolAutomating2019}, built on the \gls{owl} \glsxtrshort{api}~\cite{horridgeOWLAPIJava2011a}, with HermiT~\cite{glimmHermiTOWL22014a} as the underlying reasoner for this work. Documentation was generated automatically using \pgls{widoco}~\cite{garijoWIDOCOWizardDocumenting2017}. To ensure reproducibility and platform independence, both \glsxtrshort{robot} and \gls{widoco} were executed via Docker containers. The implementation for comparing versions of the \gls{gtfs} ontologies is based on the \gls{owl} \glsxtrshort{api}. 

Naming conventions were selected to balance consistency with the \gls{gtfs} specification and established ontology engineering practices. Datatype properties derived from \gls{gtfs} fields retain the original \gls{gtfs} naming conventions (e.g. \texttt{agency\_id} and \texttt{route\_type}) to maintain familiarity for \gls{gtfs} practitioners and facilitate mapping between tabular \gls{gtfs} data and ontology entities. In contrast, ontology classes and object properties adopt conventional CamelCase naming styles commonly used within \glspl{swt}.

The workflow is automated, allowing both ontology variants and their accompanying documentation to be regenerated from scratch whenever modifications are made to the generation scripts. This reduces the risk of inconsistencies between artefacts and supports the long-term maintenance of the ontologies.

\subsection{Modelling Decisions} \label{sec:modelling-decisions}
\noindent\textbf{Dataset Files as Classes}\quad
Each \gls{gtfs} dataset file was modelled as an \gls{owl} class. Dataset files represent the primary conceptual entities within a \gls{gtfs} feed, with each row corresponding to an instance of the associated class~\cite[\href{https://github.com/google/transit/blob/2ce6aa79e3fa7bdbaf19d2a12765cee5b9fdd699/gtfs/spec/en/reference.md\#dataset-files}{\texttt{3c9e7b9}}]{Transit}. For example, records within \texttt{agency.txt} are represented as instances of \texttt{gtfs:Agency}, whilst records within \texttt{routes.txt} are represented as instances of \texttt{gtfs:Route}. This decision follows the structure of the \gls{gtfs} specification (in which each file describes a distinct transport concept) and the methodological patterns of both \linkedgtfs and \gtfsmadridbench. Within the scope defined in \Cref{sec:scope}, classes were generated for the seven required or conditionally required files, which collectively form the core of a \gtfsschedule feed.

\noindent\textbf{Field Types as Datatypes}\quad \label{sec:field_types}
\Gls{gtfs} defines a collection of field types that specify the lexical and semantic constraints applicable to field values~\cite[\href{https://github.com/google/transit/blob/2ce6aa79e3fa7bdbaf19d2a12765cee5b9fdd699/gtfs/spec/en/reference.md\#field-types}{\texttt{3c9e7b9}}]{Transit}. Rather than mapping all field types directly to \glsxtrshort{xsd} datatypes, each \gls{gtfs} field type was represented as an \gls{owl} datatype within the \gtfsdl. This approach preserves the constraining semantics defined by the \gls{gtfs} specification. Where an equivalent datatype already exists, the \gls{gtfs} datatype was defined as equivalent to the corresponding \glsxtrshort{xsd}. For example, \texttt{text}, \texttt{id}, and \texttt{phone\_number} were represented as aliases of \texttt{xsd:string}, whilst \texttt{url} was mapped to \texttt{xsd:anyURI}. Several \gls{gtfs} datatypes impose lexical constraints that are not captured by standard \glsxtrshort{xsd} datatypes. These were represented using restricted datatypes. Examples include \texttt{color}, \texttt{date}, \texttt{email}, \texttt{language\_code}, and \texttt{time}, which were modelled using regular-expression constraints derived from the \gls{gtfs} specification. Numeric datatypes with bounded value ranges were represented using datatype restrictions. For example, \texttt{latitude} and \texttt{longitude} were constrained to the ranges $[-90,90]$ and $[-180,180]$ respectively, whilst \texttt{nonNegativeFloat} was defined using a lower bound of zero. Enumerated datatypes were represented using finite sets of permitted values. Examples include \texttt{currency\_code}, whose values correspond to the \glsxtrshort{iso}\,4217 currency codes, and \texttt{timezone}, whose values correspond to the \gls{iana} time-zone identifiers. 

As the datatype restrictions used in \gtfsdl are not fully supported within the \glsxtrshort{owlrl} profile, constrained and enumerated datatypes were replaced by their nearest equivalent \glsxtrshort{xsd} datatypes. While this reduces the ontology's ability to express value-level validation constraints, it enables compliance with the \glsxtrshort{owlrl} profile and compatibility with rule-based reasoning systems.

\noindent\textbf{Fields as Properties}\quad
Fields defined within \gls{gtfs} dataset files were modelled as \gls{owl} properties. Fields whose values correspond to literals were represented as data properties, whilst fields representing relationships between dataset files were represented as object properties. To maintain traceability between \gls{gtfs} datasets and the ontology, property names preserve the original \gls{gtfs} field names. Consequently, a field such as \texttt{agency\_name} is represented directly as the datatype property \texttt{gtfs:agency\_name}. Fields designated as primary keys within the \gls{gtfs} specification were additionally represented using \texttt{owl:hasKey}, enabling individuals to be uniquely identified according to the identifier fields defined by the specification whilst preserving compatibility with \gls{owl} reasoning. For example, the \texttt{agency\_id} field is declared as a key for the class \texttt{gtfs:Agency}.


\noindent\textbf{Presence}\quad
\gtfsschedule assigns presence conditions to files and fields, describing whether they are \textit{required}, \textit{optional}, \textit{conditionally required}, \textit{conditionally forbidden}, or \textit{recommended}~\cite[\href{https://github.com/google/transit/blob/2ce6aa79e3fa7bdbaf19d2a12765cee5b9fdd699/gtfs/spec/en/reference.md\#presence}{\texttt{3c9e7b9}}]{Transit}. These conditions are expressed in natural language throughout the specification and primarily serve a validation function. As discussed in \Cref{sec:scope}, numerous mature \gls{gtfs} validators already exist, and therefore the objective of this work is not to replicate the complete \gls{gtfs} validation ecosystem within \glspl{swt}. Nevertheless, a subset of presence conditions can be represented directly within \glsxtrshort{owldl}. In particular, cardinality constraints were used to capture requirements on the number of values that may be associated with a property. Required fields were modelled using exact cardinality restrictions, whilst optional fields were typically represented using maximum cardinality restrictions. For example, the fields \texttt{agency\_name}, \texttt{agency\_url}, and \texttt{agency\_timezone} are defined as required within \texttt{agency.txt} and are therefore modelled using cardinality-one restrictions. More complex presence conditions, particularly those that depend upon the values of other fields or records, were not encoded within the ontology. Such constraints are better suited to dedicated validation frameworks such as \gls{shacl}, and for now remain the responsibility of existing \gls{gtfs} validation tools.

\noindent\textbf{Derived Classes}\quad
Several \gls{gtfs} fields are defined as enumerations whose values correspond to specific concepts within the domain. As discussed in \Cref{sec:field_types}, these enumerations were represented in \gtfsdl using restricted datatypes that constrain values to the permitted set defined by the specification. Whilst this representation preserves the original \gls{gtfs} specification, the resulting values often correspond to concepts that are useful to represent explicitly within an ontology. Therefore, a collection of derived classes were introduced to capture the semantics associated with particular enumeration values. These classes were defined using equivalence axioms based on property-value restrictions, enabling class membership to be inferred automatically by a reasoner. For example, the \texttt{cemv\_support} field indicates whether an agency supports contactless payment using \gls{cemv}. In addition to preserving the original field as a datatype property, the ontology defines classes such as \texttt{AgencyWithCEMVSupport} and \texttt{AgencyWithoutCEMVSupport}. These are defined through restrictions on the value of the \texttt{cemv\_support} property. Consequently, agencies are automatically classified whenever the corresponding field value is present.

\subsection{Reuse and Alignment With Previous Work}
To support the continuity of \linkedgtfs and \gtfsmadridbench whilst reflecting the current \gls{gtfs} specification, our ontology aligns with terms from the original vocabularies using \gls{skos} mapping relations. Where concepts remain unchanged between the vocabularies, we declare \texttt{skos:closeMatch} relationships. Where \gls{gtfs} has evolved, or where \linkedgtfs and \gtfsmadridbench employ legacy structures, updated entities are introduced and linked to their predecessors using, \texttt{skos:broadMatch}, and \texttt{skos:relatedMatch} relations, as appropriate. Specifically, \texttt{skos:closeMatch} is used where concepts correspond closely but are not considered identical, \texttt{skos:broadMatch} is used where the proposed ontology refines a concept represented more coarsely in previous work, and \texttt{skos:relatedMatch} is used where a meaningful correspondence exists despite changes in modelling structure. Together, these mappings support interoperability with existing \linkedgtfs and \gtfsmadridbench resources whilst accommodating the evolution of the \gls{gtfs} specification and the differing modelling approaches.

\subsection{A Modular-Structure Perspective on Reusability} \label{sec:existing-terms}
Modules, subsets of an ontology, have become a standard tool for supporting ontology reuse, comprehension, and interoperability~\cite{grauModularReuseOntologies2008,yangWhatSurpriseComputing2024,koopmannDeductiveModuleExtraction2020,konevSemanticModularityModule2008,ghilardiDidDamageMy2006,sattlerWhichKindModule2009}. For locality-based modules~\cite{grauModularReuseOntologies2008}, a module $\mathcal{M}$ for a given signature, a set of terms, can be extracted efficiently. However, the number of distinct modules of an ontology may still be exponential in the size of the ontology, or in the size of its signature. \Gls{ad} provides a compact representation of this modular structure by identifying a linear number of atoms, also called genuine modules, together with the dependency relation between them~\cite{delvescovoModularStructuresAtomic2020}. An atom $\mathfrak{a}$ of an ontology $\mathcal{O}$ is a set of axioms such that $\mathfrak{a} \subseteq \mathcal{O}$. For any two axioms $\alpha,\beta \in \mathfrak{a}$ and any module $\mathcal{M}$ of $\mathcal{O}$, we have $\alpha \in \mathcal{M}$ if and only if $\beta \in \mathcal{M}$. We say that an atom $\mathfrak{a}$ depends on an atom $\mathfrak{b}$, written $\mathfrak{a} \succeq \mathfrak{b}$, if every module containing $\mathfrak{a}$ also contains $\mathfrak{b}$. We write $\mathfrak{A}(\mathcal{O})$ for the atomic decomposition of $\mathcal{O}$. The principal ideal of an atom $\mathfrak{a}$ is defined as $\mathop{\downarrow\mathfrak{a}} = \bigcup \{ \mathfrak{b} \mid \mathfrak{b} \in \mathfrak{A}(\mathcal{O}),\ \mathfrak{a} \succeq \mathfrak{b} \}$. It is a genuine module, a module that cannot be further split into a union of modules.

\begin{figure}[ht]
    \centering
    \includegraphics[width=0.9\columnwidth]{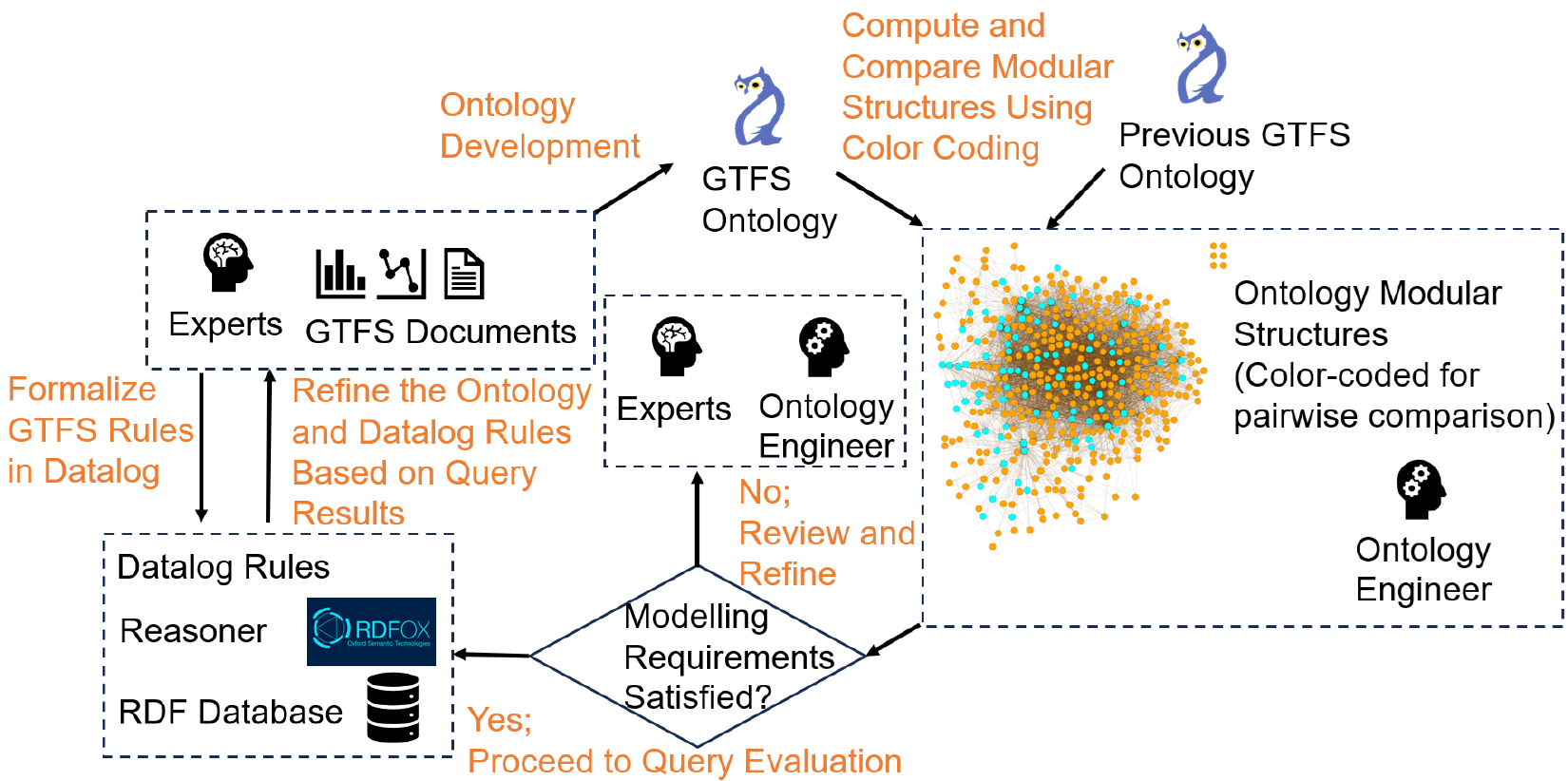}
    \caption{Overview of the proposed method for \glsxtrshort{gtfs} ontology and rule development, incorporating modular structure analysis and query-based validation.}
    \label{fig:method}
\end{figure}

In this work, we use \gls{ad} to characterise the latent modular structure of the ontology and to provide a structural view of how the ontology has evolved relative to its previous version. Specifically, we use \gls{ad} induced by bottom syntactic locality-based modules~\cite{grauModularReuseOntologies2008}, since previous studies~\cite{delvescovoModularStructuresAtomic2020} have shown that such modules tend to yield a more fine-grained decomposition for industrial ontologies, and thus provide a more detailed structural view. Given that the main motivation of this work is to provide a \gls{gtfs} ontology with more expressive axioms, we reuse an existing \gls{ad}[-based] approach~\cite{dhandaOntologybasedFrameworkModelling2026} to support ontology maintenance as the underlying specifications evolve. As shown in \Cref{fig:method}, knowledge from the \gls{gtfs} specification is formalised independently as ontology axioms and Datalog rules. 
We perform pairwise comparisons of the \gls{ad} of our ontology with \linkedgtfs~\cite[\texttt{\href{https://github.com/OpenTransport/linked-gtfs/blob/fc12d51feed4a29cb83384b360de5df8c5c5a7db/gtfs.ttl}{ac3a0eb}}]{colpaertLinkedgtfs2016} and \gtfsmadridbench~\cite[\texttt{\href{https://github.com/oeg-upm/gtfs-bench/blob/7fcdaa7456ef506d9eb2d7354550d35eb0209932/ontology/gtfs.ttl}{61c2bf9}}]{chavesGtfsbench2016} to inform discussions between domain experts and ontology engineers on the structural implications of modelling choices. 

\section{The Artefact}

\subsection{Artefact Overview}
The ontologies, supporting scripts, and documentation are openly available in the project repository~\cite{preeceGtfsontology2026}. This paper describes the \texttt{v0.4.0} pre-release of the artefact, which corresponds to a tagged snapshot of the repository. To support reproducibility, the repository includes: the released ontology serialisation; the Python-based generation pipeline used to construct the \gls{owl} \gls{dl} axioms; and a test suite to check the correctness of the ontologies.

\subsection{Example Modelling Patterns}
\Gls{gtfs} uses a single \texttt{stops.txt} file to represent several distinct types of passenger-facing ``stops'', platforms, stations, entrances, and boarding areas. This simplifies data publication, but conflates conceptually distinct entities within a single concept. \linkedgtfs and \gtfsmadridbench introduce these concepts separately to the superclass, but do not formalise the requirements. Our ontology introduces a modelling pattern centred on the class \texttt{gtfs:StopLocation}\footnote{In the \gls{gtfs} documentation and in the previous work, this superclass is referred to as \textit{Stop}. However, we identify that a separate concept of Stop exists as a subclass based on the \texttt{location\_type=0} field. As such, we rename the superclass to StopLocation, to distinguish between the superclass and subclass.}, with a hierarchy of subclasses that capture the semantics of the \texttt{location\_type} field. \texttt{StopLocation} instances are uniquely identified by their \texttt{stop\_id} and may participate in hierarchical relationships through \texttt{gtfs:hasParentStation} and its inverse \texttt{gtfs:isParentStationOf}. 

The ontology distinguishes between structural classifications that can be represented directly in \glsxtrshort{owl} and classifications that require procedural interpretation of \gls{gtfs} semantics. For example, \glsxtrshort{owl} captures the hierarchy of stop location concepts and their disjointness, whereas Datalog rules are used to infer whether a particular stop is a station, platform, entrance, or boarding area from its \texttt{location\_type} and parent-station relationships. Listing~\ref{lst:stop-hierarchy} presents an excerpt of the ontology hierarchy. The distinction between parentless and child stop locations is especially important because \gls{gtfs} overloads the meaning of \texttt{location\_type=0}. A record with \texttt{location\_type=0} may represent either a stop or a platform depending on whether it has a parent station. The ontology therefore models only the shared concept \texttt{gtfs:StopOrPlatform}, while Datalog rules perform the final classification. Specifically, a parentless stop location is inferred as a \texttt{gtfs:Stop}, whereas a stop location associated with a parent station is inferred as a \texttt{gtfs:Platform}. Similar rules classify stations, entrances, generic nodes, and boarding areas from their corresponding \texttt{location\_type} values. A second modelling pattern concerns wheelchair accessibility. \Gls{gtfs} defines accessibility using the field \texttt{wheelchair\_boarding}, whose interpretation varies according to the type of stop location and its position within the stop hierarchy. In particular, a value of \texttt{0} does not always indicate unknown accessibility; rather, it  can signify that accessibility information should be inherited from the parent station. This inheritance behaviour cannot be expressed directly in \gls{owl} and is therefore implemented using Datalog rules. The ontology defines a generic accessibility hierarchy that separates accessible and inaccessible stop locations, together with specialised subclasses for platforms, entrances, and parentless stops. Listing~\ref{lst:wheelchair-hierarchy} shows the corresponding ontology pattern.

This pattern enables the ontology to represent both explicit and inherited accessibility information. When a parentless stop location is assigned \texttt{wheelchair\_boarding=1} or \texttt{2}, the corresponding accessible or inaccessible classification is inferred directly. For platforms and entrances, however, accessibility may be inherited from the parent station when \texttt{wheelchair\_boarding=0} or when the field is omitted entirely. Consequently, the materialised knowledge graph exposes accessibility classifications such as \texttt{gtfs:WheelchairAccessiblePlatform} and \texttt{gtfs:WheelchairAccessibleEntranceOrExit} without requiring applications to reimplement \gls{gtfs}[-specific] inheritance logic.


\section{Evaluation}

\subsection{Ontology Size and Modular Structure}
To give an overview of the four \gls{gtfs} ontologies (\linkedgtfs, \gtfsmadridbench, \gtfsdl, \gtfsrl), we compare their signatures (the sets of entities occurring in them), \glsxtrshortpl{tbox} (their terminological parts) and modular structures. To this end, we compute their bottom \glspl{ad} and present the results in Table~\ref{tab:OntologyStatistics}. 
\begin{table}[ht]
    \centering
    \caption{Comparison of the signatures, \glsxtrshortpl{tbox} and \glspl{ad} of the four \gls{gtfs} ontologies.}
    \label{tab:OntologyStatistics}
    \resizebox{\textwidth}{!}{%
        \begin{tabular}{lrrrrrrrrrr}
            \toprule
            & \multicolumn{3}{c}{\textbf{Signature}}
            & \multicolumn{2}{c}{\textbf{\glsxtrshort{tbox}}}
            & \multicolumn{5}{c}{\textbf{\glsxtrshort{ad}}} \\
            \cmidrule(r){2-4}
            \cmidrule(lr){5-6}
            \cmidrule(l){7-11}
            \textbf{Ontology}
            & \textbf{\#C}
            & \textbf{\#OP}
            & \textbf{\#DP}
            & \textbf{\#Ax}
            & \textbf{AvL}
            & \textbf{\#Atom}
            & \textbf{AvS}
            & \textbf{AvL}
            & \textbf{\#Ax}
            & \textbf{Cov(\%)} \\
            \midrule
            \linkedgtfs
            & 30 & 19 & 24
            & 72 & 1.67
            & 48 & 1.50 & 2.50 & 72 & 100.00 \\

            \gtfsmadridbench
            & 67 & 57 & 50
            & 187 & 2.17
            & 105 & 1.78 & 3.87 & 187 & 100.00 \\
            \midrule
            \gtfsrl
            & 87 & 23 & 67
            & 349 & 1.67
            & 170 & 2.01 & 3.33 & 342 & 97.99 \\

            \gtfsdl
            & 87 & 23 & 67
            & 545 & 1.98
            & 76 & 6.66 & 13.80 & 506 & 92.84 \\
            \bottomrule
        \end{tabular}%
    }
\end{table}
For each ontology, we give the number of classes (\textbf{\#C}), object properties (\textbf{\#OP}) and data properties (\textbf{\#DP}) in its signature, and the number (\textbf{\#Ax}) and average length (\textbf{AvL}) of its \glsxtrshort{tbox} axioms.\footnote{Our notion of axiom length is based on that defined in~\cite[p.~24]{delvescovoModularStructureOntology2013}.} For each \gls{ad}, we give the number of atoms (\textbf{\#Atom}), their average size (\textbf{AvS}) and length (\textbf{AvL}), the number of axioms occurring in atoms (\textbf{\#Ax}), and the percentage of \glsxtrshort{tbox} axioms occurring in the \gls{ad} (\textbf{Cov}). The size of an atom is the number of axioms it contains, while its length is the sum of the lengths of those axioms.

Note that, although the two versions of our ontology contain the same numbers of classes and properties, \gtfsdl contains roughly twice as many axioms as \gtfsrl. The axioms in the former are also longer on average. The \gls{ad} of \gtfsdl, however, consists of fewer atoms (76 as opposed to 170), with considerably larger atoms on average (6.66 as opposed to 2.01 axioms per atom).

Not all \glsxtrshort{tbox} axioms occur in the \glspl{ad} of our two ontologies, as reflected in their coverage values of 97.99\% and 92.84\%, respectively. In \gtfsrl, the seven excluded axioms are key axioms, e.g. \texttt{:Agency owl:hasKey (:agency\_id)}, which specifies \texttt{agency\_id} as a key for \texttt{Agency}. In \gtfsdl, the 39 excluded axioms comprise the same seven key axioms, 16 tautological axioms of the form $A \sqsubseteq \top$, and 16 datatype definition axioms.

Comparing the two previous ontologies, \gtfsmadridbench contains more than twice as many axioms as \linkedgtfs (187 as opposed to 72), and its \gls{ad} also contains more than twice as many atoms (105 as opposed to 48). In contrast, although \gtfsrl contains considerably more axioms than \gtfsmadridbench (349 as opposed to 187), their \glspl{ad} contain a similar number of atoms (170 and 105, respectively). The \gls{ad} of \gtfsdl contains even fewer atoms (76), despite its substantially larger \glsxtrshort{tbox}.

\subsection{Pairwise Comparison of \Glsxtrshortpl{ad}}

To investigate the evolution of \gls{gtfs} ontologies, inspired by~\cite{matentzogluModulebasedClassificationOWL2016}, we compare their \glspl{ad} to identify signatures shared between different versions and examine how these terms are distributed across their modular structures. In particular, the dependency relations between atoms allow us to examine how terms shared with earlier ontologies occur in the modules of later ones.

\begin{figure}[ht!]
    \centering

    \begin{subfigure}[t]{0.49\linewidth}
        \centering
        \includegraphics[
            width=\linewidth,
            height=0.11\textheight,
            keepaspectratio
        ]{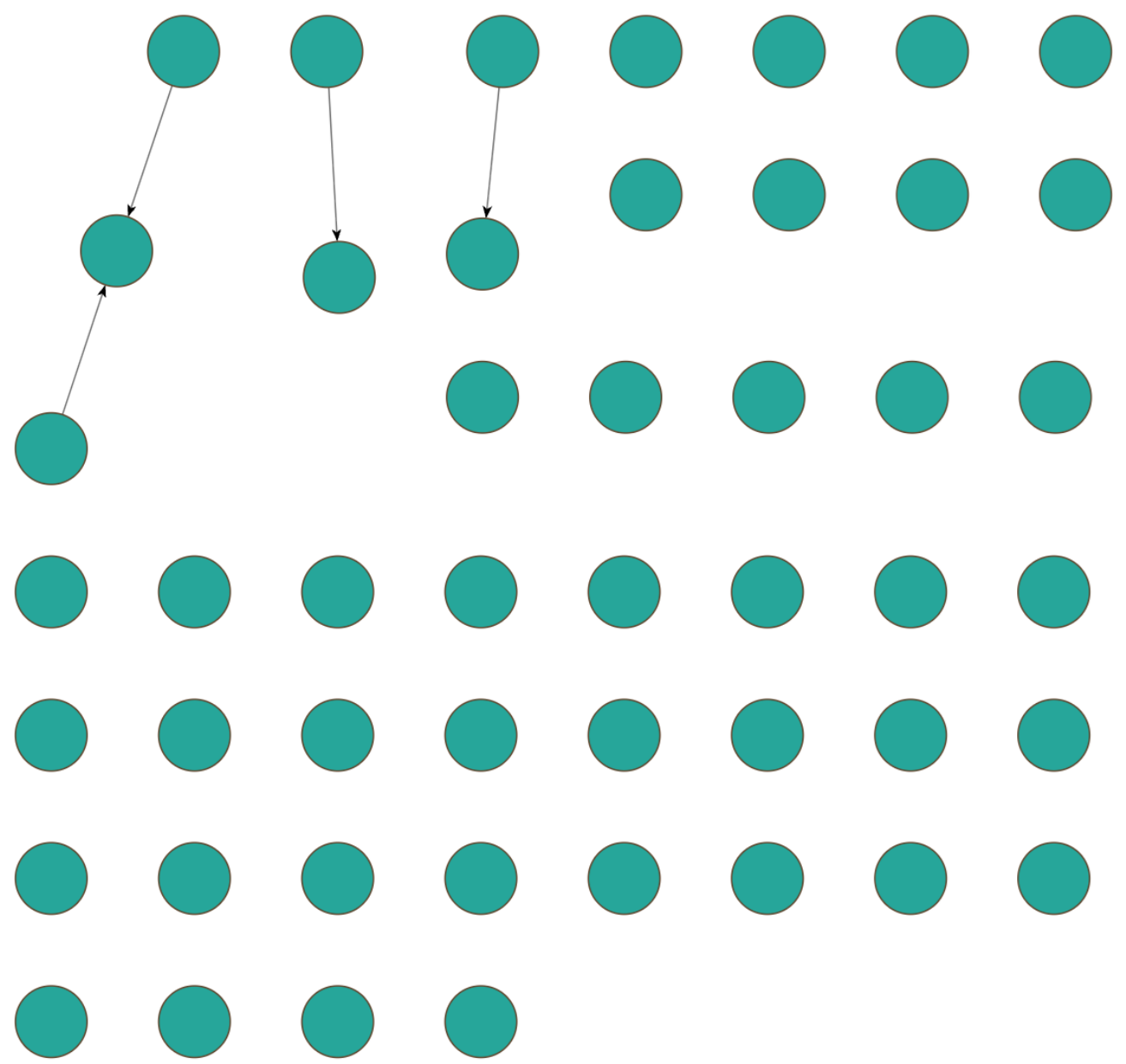}
        \caption{\linkedgtfs}
        \label{fig:gtfsComparison-a}
    \end{subfigure}
    \hfill
    \begin{subfigure}[t]{0.49\linewidth}
        \centering
        \includegraphics[
            width=\linewidth,
            height=0.20\textheight,
            keepaspectratio
        ]{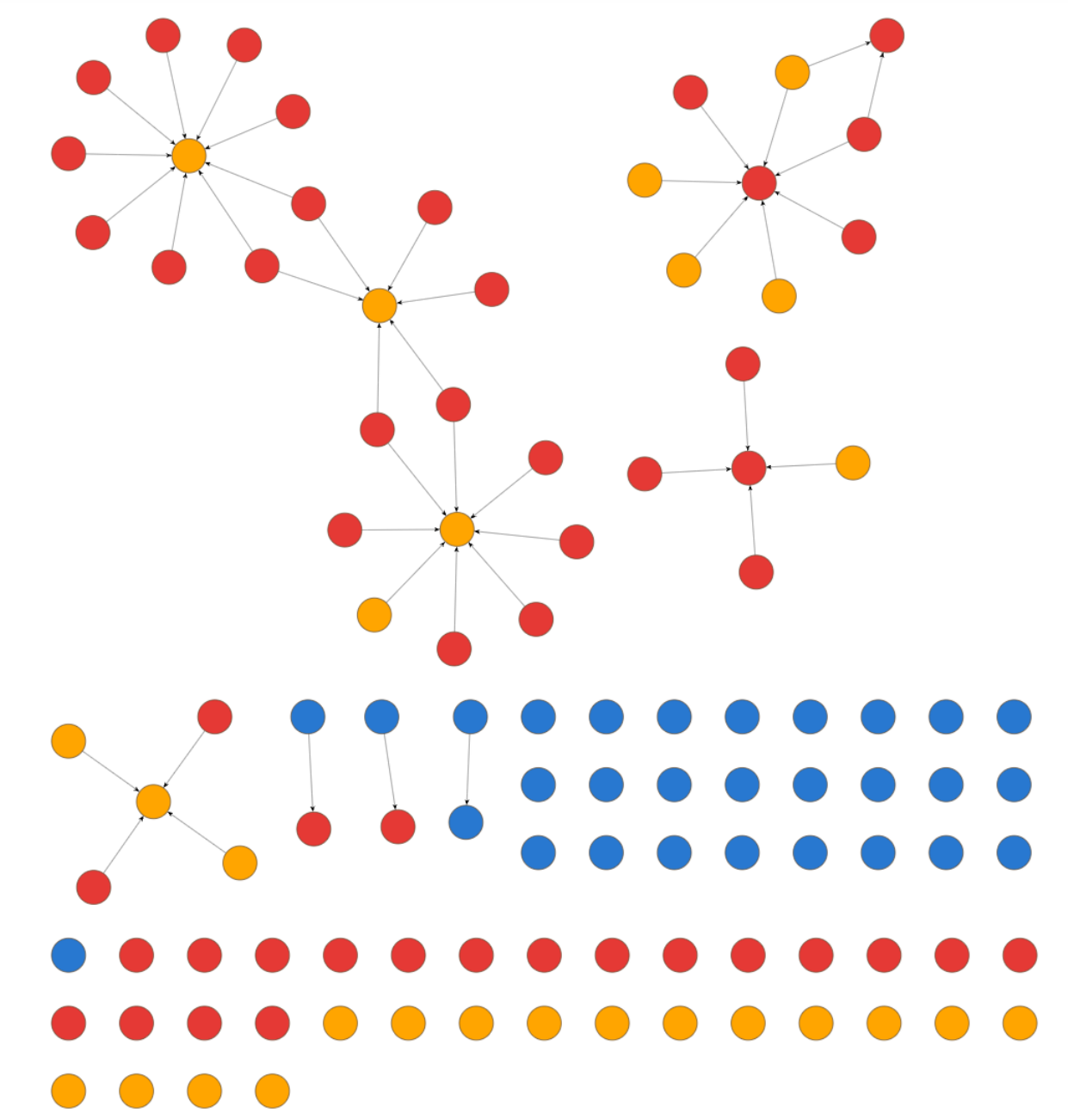}
        \caption{\gtfsmadridbench vs. \linkedgtfs}
        \label{fig:gtfsComparison-b}
    \end{subfigure}

    \vspace{0.2em}

    \begin{subfigure}[t]{0.49\linewidth}
        \centering
        \includegraphics[
            width=\linewidth,
            height=0.20\textheight,
            keepaspectratio
        ]{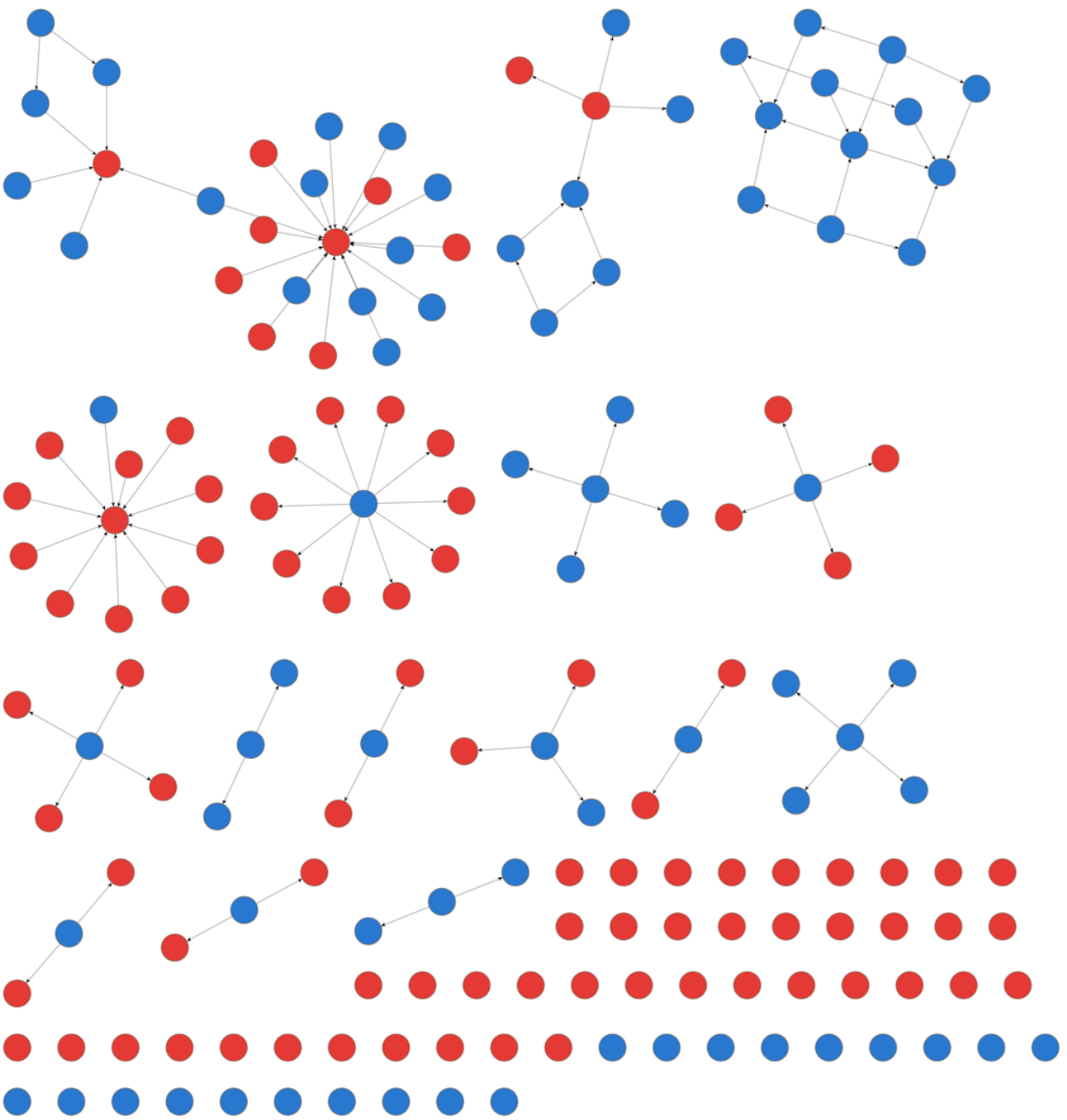}
        \caption{\gtfsrl vs. \linkedgtfs}
        \label{fig:gtfsComparison-c}
    \end{subfigure}
    \hfill
    \begin{subfigure}[t]{0.49\linewidth}
        \centering
        \includegraphics[
            width=\linewidth,
            height=0.20\textheight,
            keepaspectratio
        ]{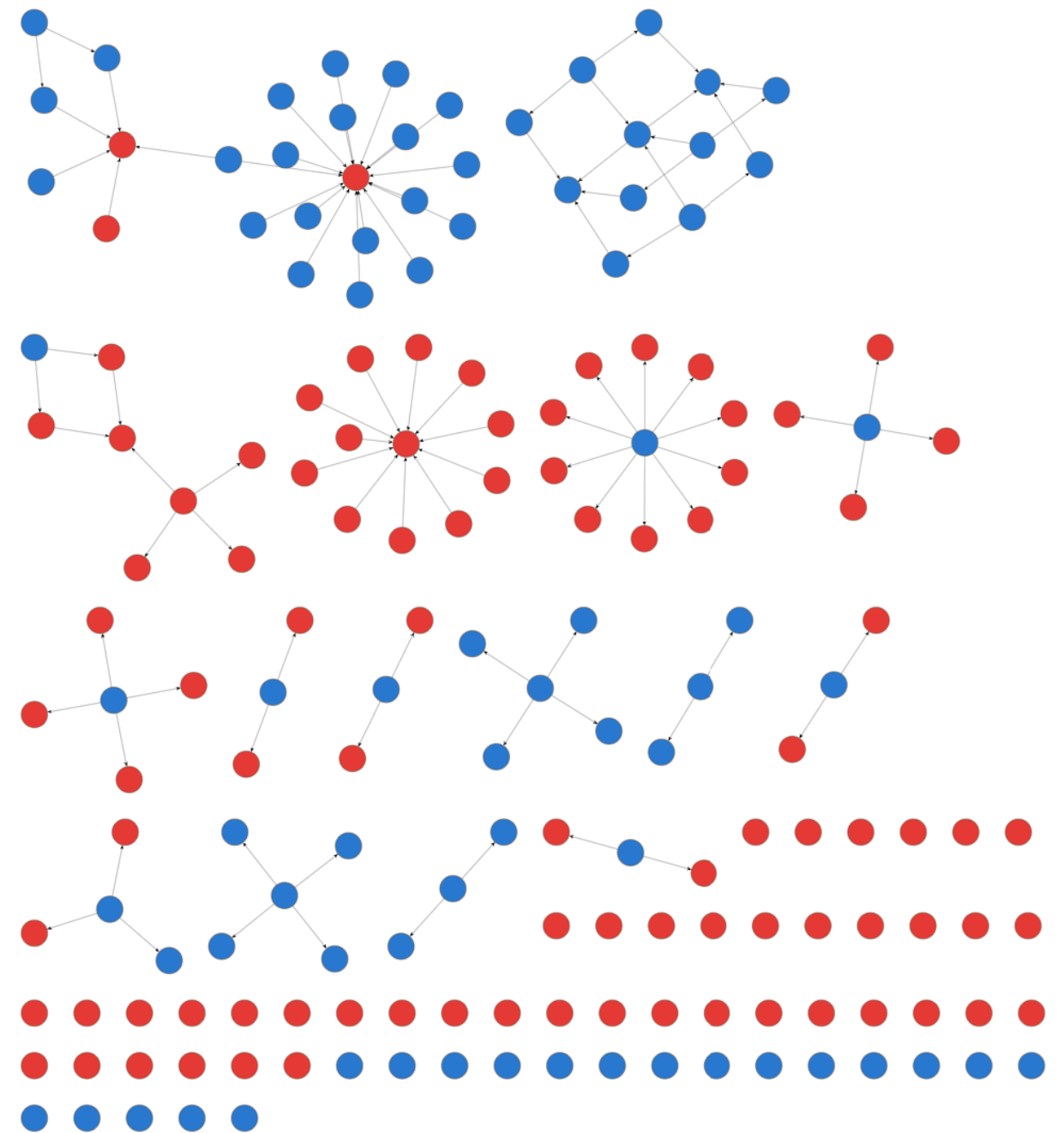}
        \caption{\gtfsrl vs. \gtfsmadridbench}
        \label{fig:gtfsComparison-d}
    \end{subfigure}

    \vspace{0.2em}

    \begin{subfigure}[t]{0.49\linewidth}
        \centering
        \includegraphics[
            width=\linewidth,
            height=0.16\textheight,
            keepaspectratio
        ]{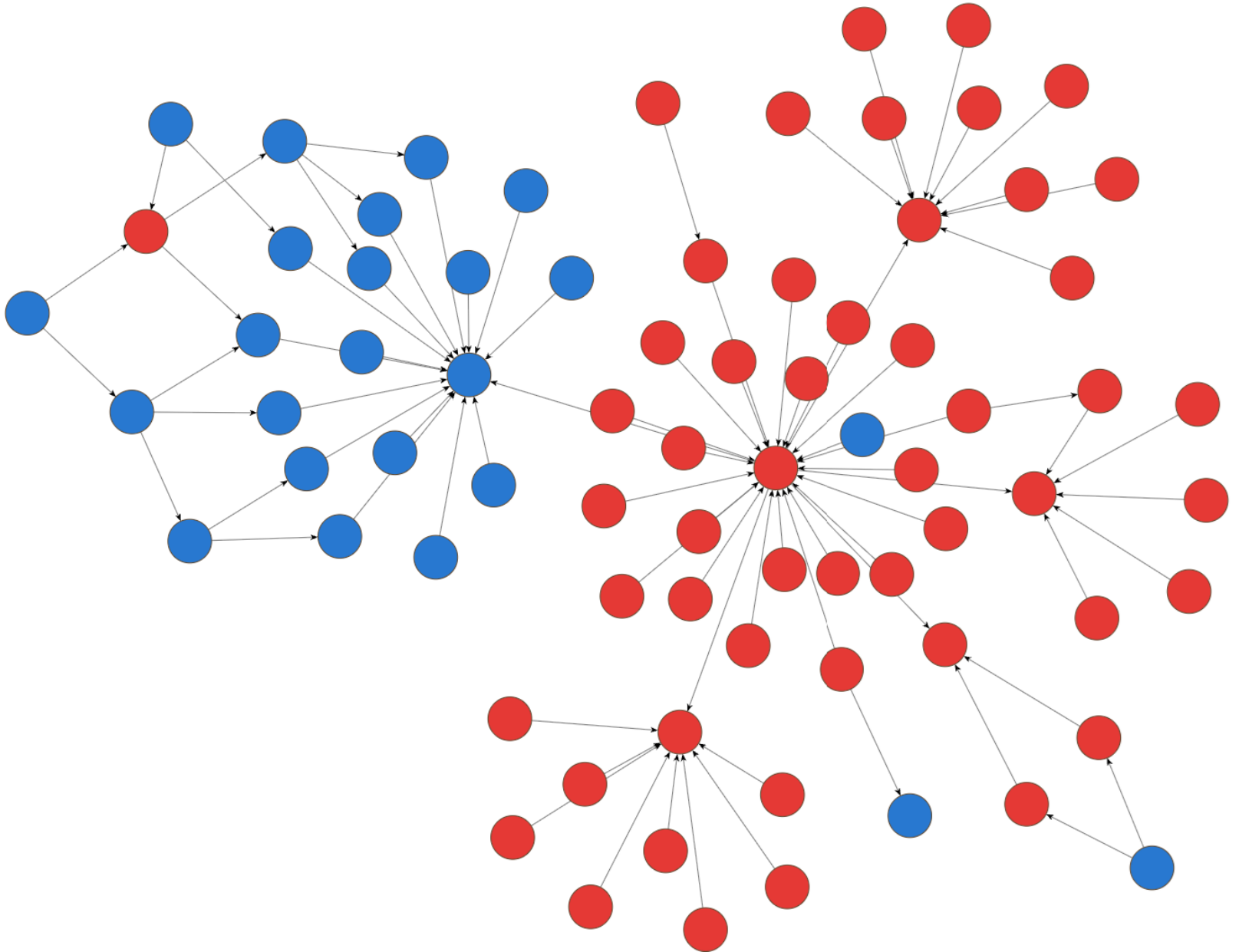}
        \caption{\gtfsdl vs. \linkedgtfs}
        \label{fig:gtfsComparison-e}
    \end{subfigure}
    \hfill
    \begin{subfigure}[t]{0.49\linewidth}
        \centering
        \includegraphics[
            width=\linewidth,
            height=0.16\textheight,
            keepaspectratio
        ]{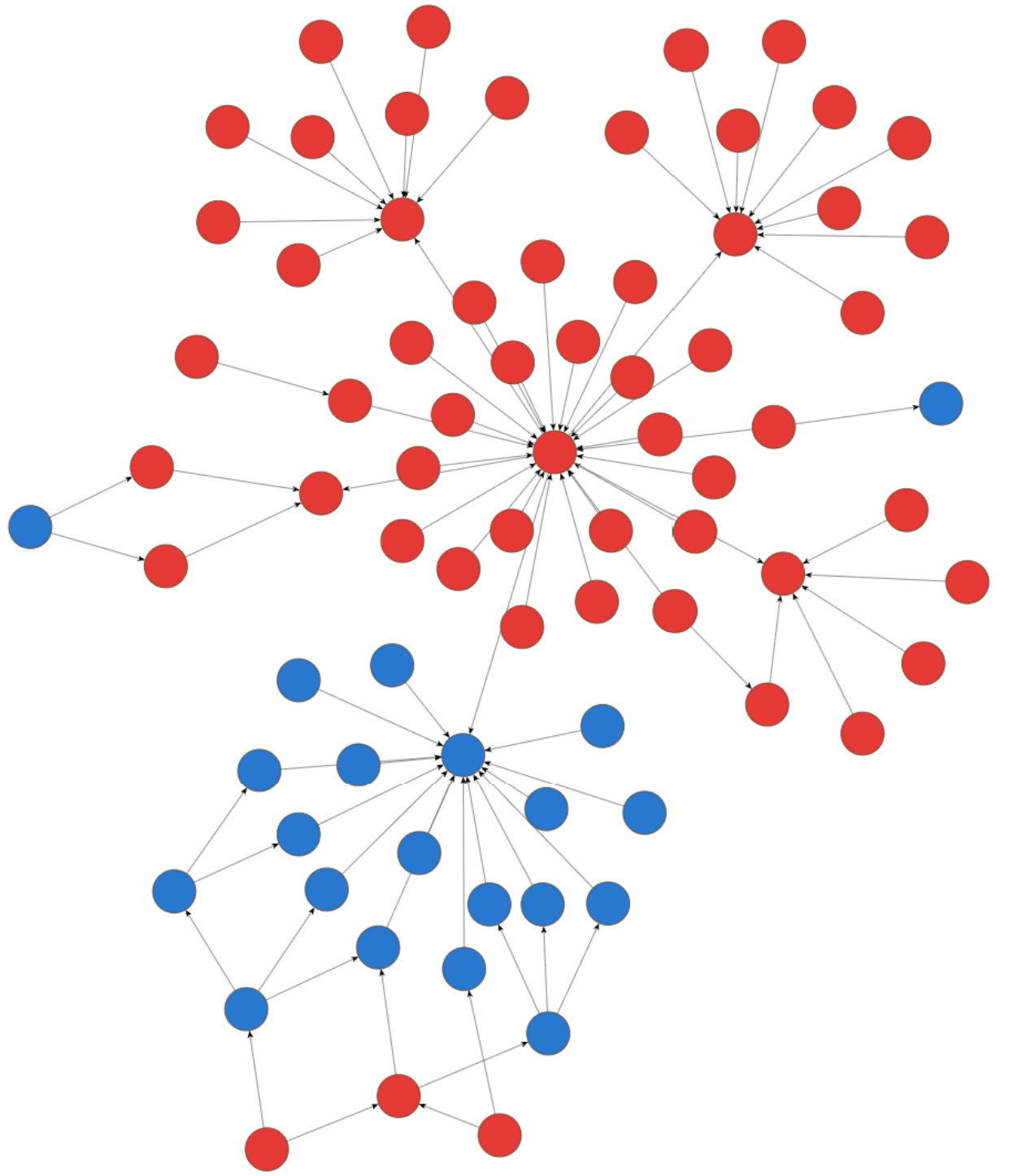}
        \caption{\gtfsdl vs. \gtfsmadridbench}
        \label{fig:gtfsComparison-f}
    \end{subfigure}

    \caption{\Glspl{ad} of \gls{gtfs} ontologies.
    Blue indicates no overlap, orange complete overlap,
    and red partial overlap. Teal denotes the absence
    of a comparison.}
    \label{fig:gtfsComparison}
\end{figure}

\Cref{fig:gtfsComparison} shows the \glspl{ad} of the \gls{gtfs} ontologies, with the colouring indicating the overlap between the signature of each atom and that of a reference ontology. 
For example, in \gtfsmadridbench vs. \linkedgtfs, we consider the \gls{ad} of \gtfsmadridbench and compare the signature of each of its atoms with that of \linkedgtfs. To account for differences in namespaces, signatures are compared using the local names and types of their entities. The overlap is complete if all terms in an atom's signature occur in the reference signature, partial if only some occur, and absent otherwise. The \glspl{ad} differ considerably in their dependency structures. \linkedgtfs, \gtfsmadridbench, and \gtfsrl contain 41, 58, and 61 isolated atoms, respectively. Each such atom yields a genuine module consisting of its own axioms. In contrast, the \gls{ad} of \gtfsdl forms a single connected component, with dependencies between its atoms. Of the atoms in \gtfsmadridbench, 27 exhibit complete overlap with \linkedgtfs, 49 partial overlap, and 29 no overlap. For \gtfsrl, 92 atoms exhibit partial overlap and 78 no overlap with either reference ontology. For \gtfsdl, 52 and 55 atoms exhibit partial overlap with \linkedgtfs and \gtfsmadridbench, with none exhibiting complete overlap.

These results show that the signatures shared with earlier ontologies is distributed across multiple atoms, rather than being confined to a single part of the decomposition. In \gtfsrl and \gtfsdl, atoms containing shared terms also contain terms absent from the respective reference ontologies. Moreover, as the genuine module associated with an atom includes the atoms on which it depends, shared terms may also occur in modules associated with atoms that have no direct overlap. The \gls{ad} thus provides a structural view of the role of shared terminology in the modular structures of different \gls{gtfs} ontologies.

\subsection{Query Evaluation}
To evaluate the correctness of the Datalog rules, we developed a suite of \num{80} \glsxtrshort{sparql} queries covering the classifications and relationships derived by the rules. To support this evaluation, we constructed a small synthetic dataset containing representative \gls{gtfs} records with a range of attribute values, including optional and omitted fields, to exercise different inference conditions. The dataset is transformed into \gls{rdf} triples using \morphkgc~\cite{arenas-guerreroMorphKGCScalableKnowledge2024} and loaded into \rdfox alongside the \glsxtrshort{owlrl} ontology and associated Datalog rules. Following materialisation, the \glsxtrshort{sparql} queries are executed against the resulting knowledge graph, and their results are compared against predefined expected outputs. This process is automated using \pytest, providing a reproducible regression-testing framework for verifying the behaviour of the rules. All \num{80} \glsxtrshort{sparql} regression tests passed, confirming that the implemented Datalog rules produced the expected classifications and relationships for the evaluated synthetic dataset.

To further evaluate the ontology, we adapted the \num{18} \glsxtrshort{sparql} queries provided by \gtfsmadridbench. These queries provide an established set of competency questions covering common \gls{gtfs} information retrieval tasks, allowing us to assess whether the ontology supports representative transport-related queries. However, differences in the underlying modelling approaches, including the representation of \gls{gtfs} entities, relationships, and inferred knowledge, prevent a straightforward comparison of query results. Consequently, we focus on demonstrating the applicability of the adapted queries rather than establishing equivalence with the original benchmark outputs. A systematic comparison of query equivalence and performance is left for future work.

\section{Discussion} \label{sec:discussion}

As discussed, ontologies in the \glsxtrshort{owldl} profile support expressive logical reasoning, but reasoning over large datasets can be computationally intractable. This raises the question of why an ontology in this profile is necessary, given that \gls{gtfs} datasets are often substantial. One motivation is the ability to examine the logical consistency of the specification itself. The \gls{gtfs} specification is a complex, collaboratively maintained resource, with \num{444} commits and \num{71} contributors at the examined revision~\cite[\href{https://github.com/google/transit/tree/2ce6aa79e3fa7bdbaf19d2a12765cee5b9fdd699}{\texttt{2ce6aa7}}]{Transit}. Consequently, its terminology and conceptual relationships may contain ambiguities or implicit assumptions that are not immediately apparent from the documentation. One such issue emerged during the development of \gtfsdl. The specification distinguishes between stops and platforms through the \texttt{location\_type} and \texttt{parent\_station} fields. However, while the notion of a child stop is implicit in the parent--child relationship, it is not explicitly defined as a distinct conceptual entity. Instead, a stop with a parent station is understood to be a platform. Consequently, the concepts of a child stop and a platform are effectively conflated within the existing terminology.

Formalising these relationships in \glsxtrshort{owldl} exposed this distinction, prompting the introduction of an explicit \texttt{ChildStopLocation} class to represent the structural relationship independently of the location type. This separates the hierarchical role of a stop location from its functional classification, allowing the ontology to express both concepts without treating them as synonymous. This example demonstrates a broader benefit of ontology engineering beyond the representation and reasoning of operational data. By requiring concepts and relationships to be defined formally, the development process can expose implicit assumptions, ambiguities, and potential inconsistencies within the underlying specification. The \gls{owldl} ontology therefore provides a means of examining the conceptual coherence of \gls{gtfs}, independently of its application to large-scale transport datasets.

The \glspl{ad} demonstrate the complementary strengths of the two ontology profiles. The greater expressivity of \gtfsdl is accompanied by a more interconnected modular structure, whereas \gtfsrl exhibits a finer-grained decomposition with fewer dependencies between atoms. Furthermore, the query-based evaluation demonstrates how the accompanying Datalog rules can operationalise implicit \gls{gtfs} semantics, providing a foundation for reasoning over transport knowledge graphs.

Future work will focus on extending the coverage, interoperability, and applicability of the ontology. First, we propose to strengthen the alignment with \linkedgtfs and \gtfsmadridbench: moving beyond the current \gls{skos} mappings towards formal semantic alignments would improve backwards compatibility, enable more direct comparisons of query results, and support a more informative \gls{ad} analysis of shared and distinct modelling structures. Second, we propose to extend the ontology to encompass additional files and concepts within \gtfsschedule, and to accommodate \gtfsrealtime. This would provide a foundation for reasoning over both planned and observed transport operations, broadening the ontology's applicability to real-time transport information systems. Finally, we propose to develop example bridge ontologies that provide triples to connect with upper-level ontologies and other existing transport ontologies. These would demonstrate how \gls{gtfs} data can be integrated with broader semantic representations without introducing unnecessary dependencies into the core ontology.

\section{Conclusion}
In this paper, we presented \gtfsdl, developed to formally represent the current specification and its embedded rules and constraints. We formalise documentation-level conditionality, cardinalities, and conceptual relationships as \glsxtrshort{owldl} axioms, providing an expressive reference model for the required \gtfsschedule files. This formalisation supports the inference of implicit concepts, including stop classifications and wheelchair accessibility categories, while providing a means of identifying conceptual ambiguities within the specification.

Rather than directly extending existing \linkedgtfs and \gtfsmadridbench ontologies, the ontology introduces independently defined entities under a distinct namespace, allowing greater control over expressivity. However, to support interoperability, we retain compatible modelling decisions where appropriate and establish explicit \gls{skos} mappings between our entities and their \linkedgtfs counterparts. We further employ \gls{ad} to characterise the logical structure of the ontologies and examine differences in their modular organisation. Recognising the computational limitations of expressive \gls{dl} reasoning over large transport datasets, we additionally provide a derived \glsxtrshort{owlrl} ontology and complementary Datalog rules to support more tractable reasoning. These artefacts are evaluated through automated \gls{sparql} regression tests using synthetic \gls{gtfs} data, alongside adapted competency queries from \gtfsmadridbench.

\newpage

\begin{credits}
\subsubsection{\ackname} This work is supported by \gls{epsrc} Grant TransiT (EP/Z533221/1).
\subsubsection{\discintname} The authors declare that they have no competing interests.\subsubsection{Declaration of Use of Generative \glsxtrshort{ai}.}
Microsoft Copilot, licensed by the University of Glasgow, was used in a limited capacity to: copy edit and improve the clarity of draft text; and assist with minor automated code completion. Generative \glsxtrshort{ai} was not used to develop the core research idea, determine the design principles or methods, or drive the scientific narrative of the paper. All content, technical decisions, and final wording were reviewed and verified by the authors, who take full responsibility for the work.
\subsubsection{Artefact Availability Statement.} The ontologies, together with all code required to generate and validate them, are publicly available in the GitHub repository~\cite{preeceGtfsontology2026}. This paper is based on v0.4.0.
\subsubsection{Artefact Maintenance Statement.} The ontologies were developed as part of the five-year \gls{epsrc}[-funded] TransiT programme, through which its maintenance and continued development will be supported. The licensing of both the ontology and its associated repository permits community contributions, encouraging collaborative development beyond the immediate research team. We therefore aim to foster an active community of researchers and practitioners who can contribute to the ontology's refinement, extension, and long-term sustainability.
\end{credits}

\renewcommand*{\glossarypreamble}{\small}
\printglossary[type=\acronymtype, title={Abbreviations}]

\bibliographystyle{splncs04}
\bibliography{%
References_Final,
References_Scopus_GTFSAdoption,
References_Scopus_GTFSOntology
}


\appendix

\section{Literature Review Searches} \label{sec:lit-review-methods}

\begin{lstlisting}[style=scopus, caption={The search string used to query the Scopus database for literature on \glsentryshort{gtfs} adoption.}, label={lst:search-string-adoption}]
TITLE-ABS-KEY ( 
    ( 
        "General Transit Feed Specification" OR 
        GTFS OR 
        "Google Transit Feed Specification" 
    ) 
    W/5 
    adopt* 
)
\end{lstlisting}

\begin{lstlisting}[style=scopus, caption={The search string used to query the Scopus database for literature on \glsentryshort{gtfs} ontologies and \glsentryshortpl{kg}.}, label={lst:search-string-ontology}]
TITLE-ABS-KEY(
    (
        "General Transit Feed Specification" OR 
        GTFS OR 
        "Google Transit Feed Specification"
    ) 
    AND (
        ontolog* OR 
        "knowledge graph"
    )
) AND ( 
    EXCLUDE ( 
        DOCTYPE,"cr" 
    ) 
) AND ( 
    EXCLUDE ( 
        SUBJAREA,"BIOC" 
    ) OR EXCLUDE ( 
        SUBJAREA,"MULT" 
    ) 
)
\end{lstlisting}

\section{Example Ontology Fragments} \label{sec:ontology_fragments}
\begin{lstlisting}[style=owl,caption={Stop-location hierarchy in Manchester Syntax.},label={lst:stop-hierarchy}]
Class: gtfs:StopLocation

Class: gtfs:ParentlessStopLocation
    SubClassOf: gtfs:StopLocation
    DisjointWith: gtfs:ChildStopLocation

Class: gtfs:ChildStopLocation
    SubClassOf: gtfs:StopLocation

Class: gtfs:ParentStopLocation
    SubClassOf: gtfs:StopLocation

Class: gtfs:Stop
    SubClassOf: gtfs:StopOrPlatform

Class: gtfs:Platform
    SubClassOf: gtfs:StopOrPlatform

Class: gtfs:Station

Class: gtfs:EntranceOrExit

Class: gtfs:GenericNode
    SubClassOf: gtfs:StopLocation

Class: gtfs:BoardingArea
    SubClassOf: gtfs:StopLocation

DisjointClasses:
    gtfs:Stop,
    gtfs:Platform,
    gtfs:Station,
    gtfs:EntranceOrExit,
    gtfs:GenericNode,
    gtfs:BoardingArea
\end{lstlisting}

\begin{lstlisting}[style=owl,caption={Wheelchair accessibility hierarchy in Manchester Syntax.},label={lst:wheelchair-hierarchy}]
Class: gtfs:WheelchairAccessibleStopLocation
    SubClassOf: gtfs:StopLocation
    DisjointWith: gtfs:WheelchairInaccessibleStopLocation

Class: gtfs:WheelchairInaccessibleStopLocation
    SubClassOf: gtfs:StopLocation

Class: gtfs:WheelchairAccessiblePlatform
    SubClassOf: gtfs:WheelchairAccessibleStopLocation
    DisjointWith:
        gtfs:WheelchairInaccessiblePlatform

Class: gtfs:WheelchairInaccessiblePlatform
    SubClassOf: gtfs:WheelchairInaccessibleStopLocation

Class: gtfs:WheelchairAccessibleEntranceOrExit
    SubClassOf: gtfs:WheelchairAccessibleStopLocation
    DisjointWith:
        gtfs:WheelchairInaccessibleEntranceOrExit

Class: gtfs:WheelchairInaccessibleEntranceOrExit
    SubClassOf: gtfs:WheelchairInaccessibleStopLocation

Class: gtfs:WheelchairAccessibleParentlessStop
    SubClassOf: gtfs:WheelchairAccessibleStopLocation
    DisjointWith:
        gtfs:WheelchairInaccessibleParentlessStop

Class: gtfs:WheelchairInaccessibleParentlessStop
    SubClassOf: gtfs:WheelchairInaccessibleStopLocation
\end{lstlisting}

\end{document}